\documentclass[10pt,twocolumn,letterpaper]{article}

\ifdefined\pdfsuppressptexinfo\pdfsuppressptexinfo=15\fi
\ifdefined\pdfinfoomitdate\pdfinfoomitdate=1\fi
\usepackage{paperstyle}
\usepackage{microtype}
\usepackage{stfloats}
\usepackage[above,below]{placeins}
\usepackage{colortbl}
\usepackage{algorithm}
\usepackage{algorithmic}
\usepackage{tikz}
\usetikzlibrary{arrows.meta,positioning,calc}

\definecolor{humanblue}{RGB}{48,100,157}
\definecolor{robotgreen}{RGB}{40,125,99}
\definecolor{futureorange}{RGB}{185,106,38}
\newcommand{\resultclaim}[1]{#1}
\newcommand{\E}{\mathbb{E}}

\definecolor{linkblue}{rgb}{0.21,0.49,0.74}
\usepackage[pagebackref,breaklinks,colorlinks,allcolors=linkblue]{hyperref}

\title{RobotZero: Learning Embodiment-Agnostic Action--Contact\\World Modeling from Human Videos}

\hypersetup{
    pdftitle={RobotZero: Learning Embodiment-Agnostic Action–Contact World Modeling from Human Videos},
    pdfauthor={Jiayi Wu, Hadi Alzayer, Botao He, Zihao He, Cornelia Fermuller, Jia-Bin Huang, Furong Huang, Ruoshi Liu, Yiannis Aloimonos}
}

\author{%
Jiayi Wu \quad Hadi Alzayer \quad Botao He \quad Zihao He \quad Cornelia Fermuller\\
Jia-Bin Huang \quad Furong Huang \quad Ruoshi Liu \quad Yiannis Aloimonos\\[4pt]
{\normalsize University of Maryland, College Park}\\[2pt]
{\normalsize\urlstyle{same}Project Page: \url{https://jiayi-wu-leo.github.io/robotzero/}}
}

\begin{document}
\raggedbottom
\twocolumn[{%
    \renewcommand\twocolumn[1][]{#1}%
    \maketitle
    \vspace{-16pt}
    \begingroup\centering
        \includegraphics[width=\textwidth]{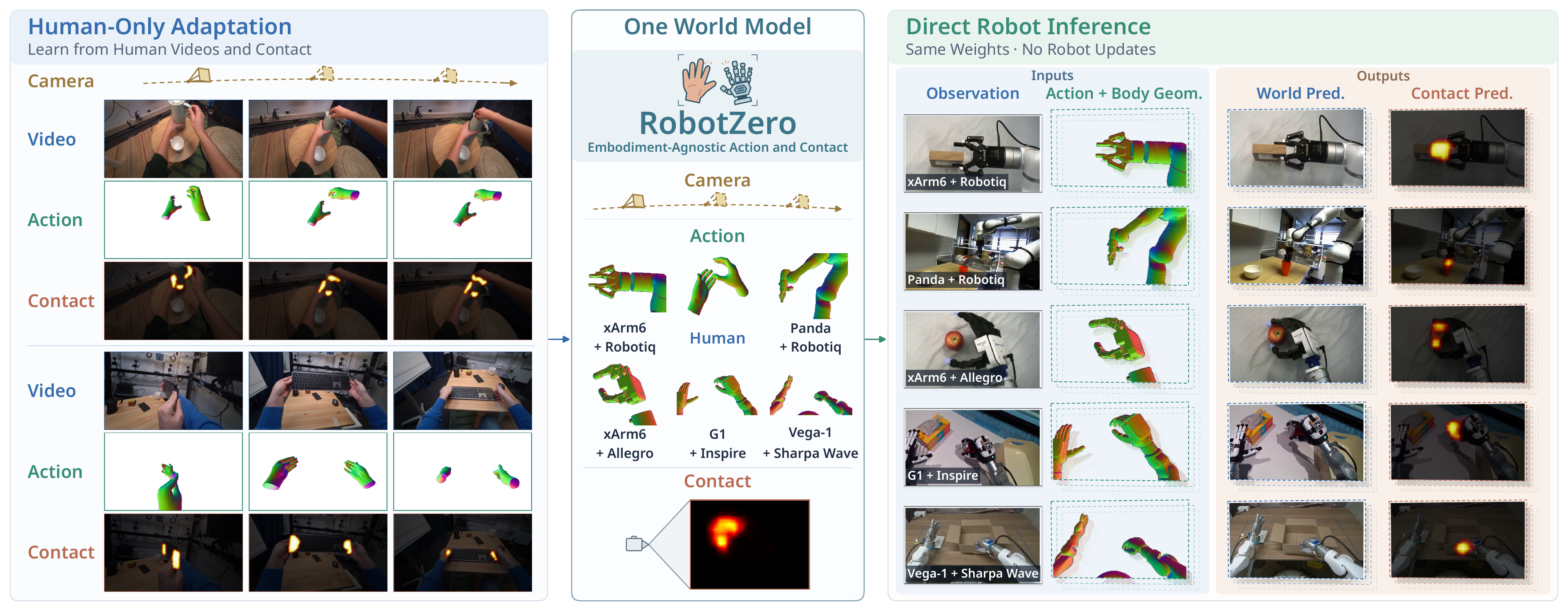}

        \captionsetup{hypcap=false}
        \captionof{figure}{\textbf{Human-only adaptation, direct robot inference.}
        Left: conditioned on human motion encoded as Visual Geometry Action (VGA), the model adapts under supervision from aligned human video and contact.
        Center: the shared representations.
        Right: the human-adapted model predicts robot video and contact without robot-specific updates.}
        \label{fig:teaser}
    \par\endgroup
}]
\begin{abstract}
Robot world models often rely on embodiment-specific action interfaces and robot interaction data, so they transfer poorly across embodiments.
Human egocentric videos often capture more diverse, flexible, and natural interactions than robot manipulation videos collected in controlled environments, and may therefore provide a particularly effective source of experience for world modeling.
The key challenge is to bridge embodiments through a shared representation.
Our central insight is that a human is one embodiment among many.
If observations, actions, and contact share one representation across bodies, human interactions alone could post-train a pretrained video model that transfers directly to diverse robot embodiments.
We introduce RobotZero, a world model built on a pretrained video diffusion backbone.
After post-training only on human egocentric interactions, RobotZero predicts action consequences and contact for grippers and dexterous hands, including humanoid platforms, without robot-specific parameter updates.
At its core is an embodiment-agnostic, dense action--contact representation with two parts.
Visual Geometry Action (VGA) describes body motion through dense surface normals in the observing camera's frame, while Visual Contact Field (VCF) represents contact in the same camera frame without fixed finger or joint indexing.
Given historical RGB, the supplied VGA, and the camera trajectory, RobotZero jointly predicts future RGB and contact.
It reads VCF directly from video-token features, without additional contact tokens or historical contact input.
Across five robot embodiments, RobotZero ranks first on 18 of 20 dataset--metric pairs for video fidelity and action following against recent world models.
It also outperforms the respective state-of-the-art contact prediction methods on human and robot videos. VLM-based ranking of predicted candidate rollouts can further improve the success rate of offline rollout selection.
\end{abstract}

\section{Introduction}
\label{sec:intro}

Given visual observations and a specified action sequence, a robot world model predicts how the environment evolves.
Whereas policies seek actions that achieve a goal, world models predict the consequences of those actions.
For manipulation, a world model must predict how the acting body interacts with objects and how those interactions change the scene.
It must also capture diverse outcomes, including successes, failures, and unexpected effects.
Learning these dynamics therefore calls for interaction data with broad coverage of scenes, motions, and outcomes.

Human egocentric video is a scalable source of such interaction data~\cite{gao2026dreamdojo}.
People manipulate objects flexibly in varied settings, with changing grasps, incidental contacts, viewpoint changes, and recovery from mistakes.
These real interactions provide the scene diversity, behavioral variety, and physical outcomes that a world model needs to capture.
Many robot manipulation datasets, in contrast, come from teleoperation in controlled laboratory settings.
They often have relatively fixed viewpoints, less fluid interactions, and a bias toward successful demonstrations.
This contrast motivates our hypothesis that human video can be a particularly effective source of interaction experience for world modeling.
The key challenge is to make this experience directly usable by a world model for a different body.

Our central insight is that \emph{a human is one embodiment among many}.
Image observations already take the same form regardless of the actor: RGB values in the observing camera's coordinates.
If actions and contact are also expressed in forms shared across bodies, human and robot episodes become instances of the same conditional prediction problem.
A world model can then learn interaction dynamics from human egocentric video and apply them through a robot's own geometry and motion.
Figure~\ref{fig:teaser} illustrates this human-to-robot transfer through a common observation, action, and contact interface.

We introduce \emph{RobotZero}, a robot world model conditioned on \emph{Visual Geometry Action (VGA)}, an embodiment-agnostic dense action representation.
VGA contains only the acting body's dense surface geometry, obtained by directly reading out its surface normals in the observing camera's frame.
Human hand meshes and robot URDFs (Unified Robot Description Format files) both produce this same type of spatial condition.
Because the known body geometry, kinematics, and camera calibration determine these normals for any candidate motion, VGA describes the planned body motion geometrically before real-world execution.
Compared with sparse joint-angle or skeletal representations, this dense geometry gives the model rich body-motion context.
Since the body geometry is given, the model can focus on learning how the body interacts with its environment.

Beyond the action input, a world model must also predict where contact occurs.
\resultclaim{We find that contact information is already partially encoded in the video generator's hidden representations.}
We therefore add a readout head that predicts a \emph{Visual Contact Field (VCF)} as an additional output.
The VCF is a dense spatial representation of contact on the object surface, independent of fixed finger or sensor layouts.

VGA is pixel-aligned with both observed and predicted frames, and VCF is pixel-aligned with the predicted frames.
We also supply the observing camera's 6DoF trajectory to account for viewpoint motion.
Together, these inputs and outputs form a shared interface that retains interaction-relevant geometry while keeping the model's input and output definitions independent of the embodiment.

With this representation, geometrically annotated human egocentric videos directly supervise the model that we later apply to robots.
During training, VGA expresses human motion, and hand--object geometry supplies the VCF targets.
On a robot, its kinematics provide the VGA conditions, and the model predicts RGB and VCF without receiving contact observations or learning a robot-specific action adapter.
\resultclaim{The resulting human-adapted model transfers directly across grippers and dexterous hands, including humanoid platforms. In our ablation, VGA also improves video fidelity and action following over hand-skeleton and 3D-track conditions (Section~\ref{sec:ablation}).}
Human-only adaptation thus connects the diversity of human experience to robot world modeling without collecting task-adaptation data for every robot.

Our contributions are:
\begin{itemize}
    \item \textbf{Unified Embodiment-Agnostic Action--Contact Representation.} We introduce a dense action--contact representation shared across human and robot embodiments. VGA provides body-surface geometry as motion context, and a VCF readout predicts contact directly from video tokens without contact observations.
    \item \textbf{Human-Only Adaptation for Cross-Embodiment Transfer.} We post-train a pretrained video diffusion model exclusively on human egocentric interactions. The resulting model predicts action consequences and contact across grippers and dexterous hands, including humanoid platforms, without robot-specific parameter updates.
    \item \textbf{World Prediction and Policy Evaluation.} RobotZero ranks first on 18 of 20 dataset--metric pairs for video fidelity and action following against recent world models. It also predicts contact more accurately than the respective state-of-the-art contact prediction methods on human and robot videos. Predicted videos retain task-outcome information and support policy ranking. Ranking predicted candidate rollouts with a vision-language model (VLM) judge can further improve the success rate of offline rollout selection.
\end{itemize}

\section{Related Work}
\label{sec:related}

\subsection{Controllable Video Diffusion}
\label{sec:related_controllable}

Video diffusion models increasingly support precise, explicit control over viewpoint, human pose, and object motion.
Camera control steers viewpoints and camera trajectories, as in ReCamMaster, ViewCrafter, GEN3C, TrajectoryCrafter, and BulletTime~\cite{bai2025recammaster,yu2025viewcrafter,ren2025gen3c,yu2025trajectorycrafter,wang2026bullettime}.
Human-motion control drives character animation using poses or reference motion, as in Wan-Animate, MultiAnimate, Uni3C, and One-to-All Animation~\cite{cheng2025wananimate,hu2026multianimate,cao2025uni3c,shi2026onetoall}.
Object-motion control directs scene dynamics through trajectories and geometric conditions, as in SymphoMotion, VerseCrafter, Diffusion as Shader (DaS), and Wan-Move~\cite{zhang2026symphomotion,zheng2026versecrafter,gu2025das,chu2025wanmove}.

Together, these methods provide a toolbox for creative generation and editing.
They mainly target visual fidelity and adherence to prescribed camera, pose, or object trajectories.
Even with combined camera, pose, and object control, however, they do not directly establish a shared interface for predicting contact-rich environmental responses to executable body actions.
This gap separates controllable video synthesis from cross-embodiment robot world modeling.

\subsection{Action-Conditioned World Models and World Action Models}
\label{sec:related_world_models}

The success of controllable video generation suggests that pretrained video generators encode implicit priors about scene geometry and dynamics.
Conditioned on observations and specified controls, a model can query these priors to synthesize possible world-state evolution and interaction consequences.
This perspective has motivated adapting video backbones for geometric scene prediction, predictive reasoning, and action generation in robotics~\cite{zhen2025tesseract,zhu2025irasim,ye2026dreamzero}.
For example, TesserAct predicts RGB, depth, and normal videos from an image and a language instruction~\cite{zhen2025tesseract}, and InterDyn controls interactive dynamics through the motion of a driving entity~\cite{akkerman2024interdyn}.
World action models further extend video prediction to policy learning: DreamZero jointly predicts future videos and robot actions~\cite{ye2026dreamzero}.

However, many robot world models remain tied to embodiment-specific action spaces and robot interaction data.
This dependence limits their direct transfer to new embodiments~\cite{zhu2025irasim,guo2025ctrl,gao2026dreamdojo}.
Recent work therefore explores shared action representations for cross-embodiment world modeling.
OSCAR and RynnWorld-Teleop use skeletal interfaces that encode body motion through projected kinematics but leave body-surface geometry implicit~\cite{wu2026oscar,zhao2026rynnworld}.
Masked Visual Actions (MVA) instead uses dense visual conditioning~\cite{alzayer2026masked}, and CLAP studies end-effector, latent-action, and language interfaces~\cite{liu2026clap}.
These methods also differ in their training data: OSCAR combines human and robot interactions, whereas MVA learns from robot interaction data~\cite{wu2026oscar,alzayer2026masked}.

\subsection{Learning from Human Videos}
\label{sec:related_human}
Human manipulation videos, particularly egocentric recordings, are increasingly used as an accessible and scalable source of interaction experience.
Yet when and how to incorporate them into training remains an open question.
Some methods train only on robot data: IRASim trains diffusion predictors from scratch~\cite{zhu2025irasim}, and Ctrl-World and BWM adapt pretrained video backbones~\cite{guo2025ctrl,bwm2026}.
Others draw on human video in different ways.
DreamDojo pretrains on human egocentric videos with latent actions before target-robot post-training~\cite{gao2026dreamdojo}.
Phantom uses generative inpainting and robot compositing to turn human demonstrations into robotized observation--action pairs for policy training~\cite{lepert2025phantom}.
Another route, $\mu_0$, learns interaction traces from human and robot videos before training robot-specific action experts~\cite{lee2026mu0}.
These approaches explore different training stages and representations for transferring human experience.
In contrast, we post-train a pretrained video diffusion backbone~\cite{nvidia2026cosmos3} only on human egocentric manipulation videos annotated with hand meshes and camera ego-motion.
The resulting embodiment-agnostic robot world model conditions on dense body surface normals through VGA (Section~\ref{sec:visual_actions}) and predicts contact from video tokens through a VCF readout (Section~\ref{sec:contact_readout}).
This shared action--contact interface lets the model predict interaction consequences across robot embodiments without robot-specific parameter updates.

\section{Method}
\label{sec:method}

\begin{figure*}[t]
    \centering
    \input{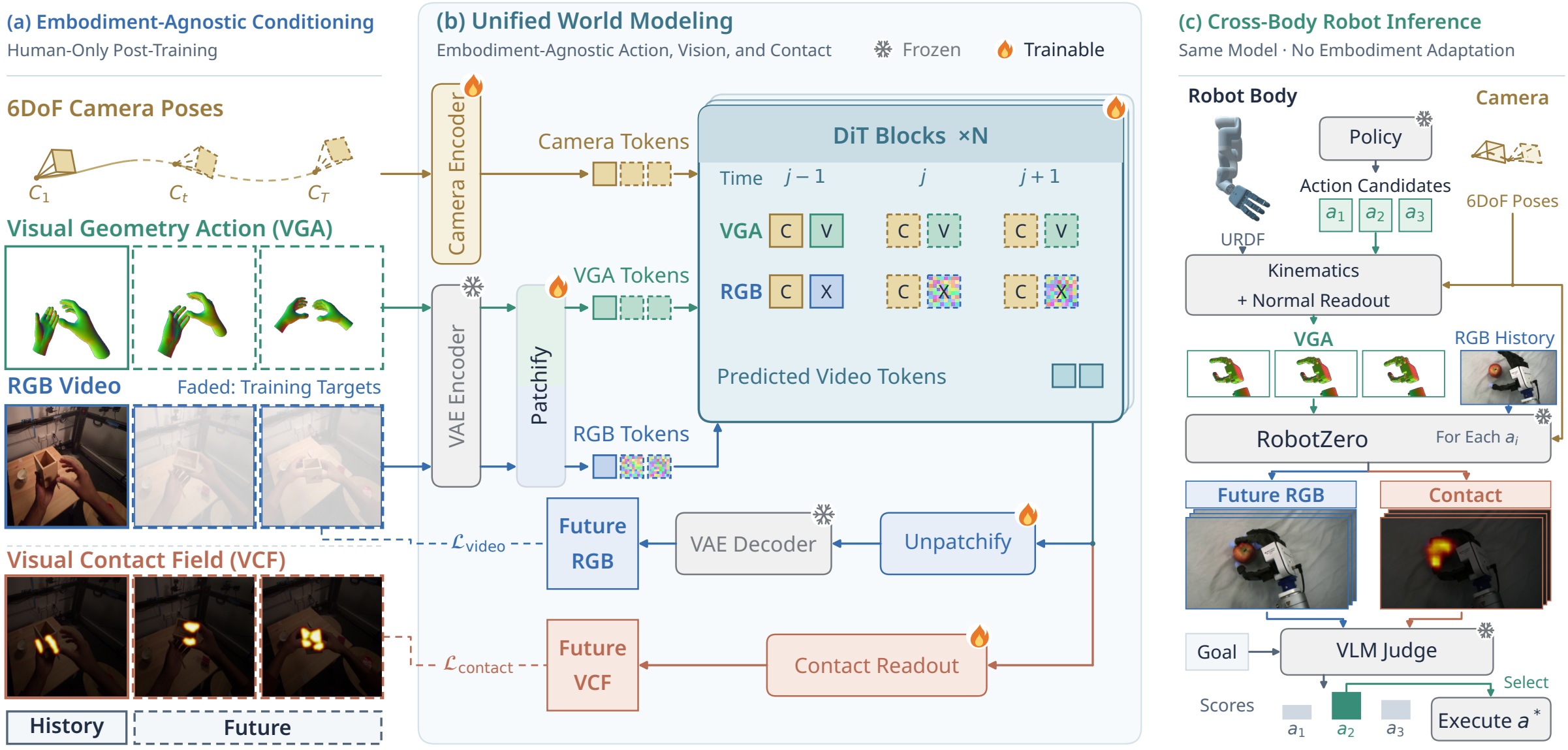}
    \caption{\textbf{RobotZero overview.}
    (a) Human-only adaptation uses historical RGB together with historical and future VGA and camera poses.
    Solid/dashed strokes denote history/future. Future RGB and contact provide supervision, and historical contact is shown only for alignment.
    Camera trajectories are schematic.
    (b) RGB and VGA share a frozen variational autoencoder (VAE) encoder and a trainable input projection. Their tokens and camera tokens form one diffusion-transformer (DiT) sequence.
    Visual Contact Fields are read directly from video-token features, without additional diffusion tokens or historical contact input.
    (c) URDF kinematics convert candidate actions into camera-aligned VGA.
    The human-adapted model predicts future RGB and contact. A goal-conditioned VLM judge scores outcomes to select among candidate rollouts.
    Images show recorded-trajectory replay.}
    \label{fig:method_overview}
\end{figure*}

RobotZero learns a robot world model from human egocentric videos through a shared action--contact interface.
We first define the prediction task and then introduce dense representations of body motion and contact that apply to both humans and robots.
Next, we describe how we adapt a pretrained video model on human data alone and how we read out contact from its video-token features.
Figure~\ref{fig:method_overview} summarizes the representation, learning, and deployment stages.

\subsection{Problem Formulation}
\label{sec:formulation}

We describe an interaction through three modalities: RGB video $X$, motion $\mathcal M=(V,C)$, and contact $Y$, represented as a VCF.
Motion combines body motion, expressed as VGA $V$, with the observing camera's 6DoF trajectory $C$.
Given historical RGB together with historical and future motion, the model predicts future RGB and contact:
\begin{equation}
    (\widehat X_{\mathrm{fut}},\widehat Y_{\mathrm{fut}})
    =F_\theta(X_{\mathrm{hist}},\mathcal M_{\mathrm{hist}},
        \mathcal M_{\mathrm{fut}};\epsilon),
    \label{eq:conditional}
\end{equation}
where $\epsilon$ denotes sampling noise.
We train $\theta$ only on human egocentric interactions and then apply the model to robot embodiments without further training.
We call this training stage human-only adaptation.

\subsection{Embodiment-Agnostic Action and Contact Representation}
\label{sec:representation}
\label{sec:visual_actions}

\paragraph{Visual Geometry Action.}
We represent body motion by directly reading out the acting body's surface normals in the observing camera's coordinate frame.
Let $q_{1:T}$ denote the configuration-space action sequence over $T$ frames, including the body's root pose and joint configuration at each time.
Given geometry and kinematics $G$, the observing-camera trajectory $C_{1:T}$, and intrinsics $\kappa$, the surface-normal readout $\mathcal N$ gives
\begin{equation}
    V_{1:T}=\mathcal N(G,q_{1:T},C_{1:T};\kappa).
    \label{eq:visual_action}
\end{equation}
For humans, tracked hand meshes provide the geometry.
For robots, URDF files specify link geometry and joint kinematics, and forward kinematics places the links along $q_{1:T}$.
In both cases, the result is a three-channel normal image aligned with RGB and with a black background.
VGA thus captures the body's projected extent and local surface orientations, without texture or future object states.
It provides dense motion context beyond joint angles or sparse skeletons.
Human and robot motion share one representation and one set of model parameters, while each body keeps its own geometry.
For fixed geometry and calibration, the action sequence and camera trajectory jointly determine the camera-aligned normal sequence.

Because camera-aligned VGA does not specify how the camera moves through the scene, we also supply the camera trajectory.
This trajectory captures viewpoint changes in egocentric video and can also represent moving onboard cameras, for example on a walking robot.
For fixed views, we use constant camera poses. Appendix~\ref{sec:implementation} details the pose convention and encoding.

\paragraph{Visual Contact Field.}
\label{sec:contact}
We represent contact as a spatial field on the manipulated object's surface, expressed in the same image coordinates as RGB and VGA.
The field describes where interaction occurs without assigning fixed finger identities or contact-sensor indices.
We derive its supervision from human hand--object geometry by projecting the contacting object-surface regions into the image.
Section~\ref{sec:contact_readout} describes how the model predicts this field from video-token features, and Appendix~\ref{sec:contact_details} specifies label construction.

\subsection{Learning from Human Egocentric Videos}
\label{sec:flow}

Human recordings with hand and object meshes, along with observing-camera trajectories, provide aligned RGB, VGA conditions, and contact labels.
We use only these human data to adapt Cosmos3-Nano~\cite{nvidia2026cosmos3}, a pretrained video model built on a diffusion transformer (DiT).
We encode RGB and VGA as separate visual streams that share temporal positions.
Historical and future VGA remain clean, whereas the RGB stream contains an observed prefix followed by a noisy future to predict.
The camera trajectory provides ego-motion conditions over the same historical and future intervals.
Figure~\ref{fig:method_overview}(b) shows how these inputs connect to video prediction and contact readout.

We jointly learn future appearance and contact by minimizing
\begin{equation}
    \mathcal L_{\mathrm{adapt}}
    =\mathcal L_{\mathrm{video}}
    +\lambda_c\mathcal L_{\mathrm{contact}}.
    \label{eq:joint_loss}
\end{equation}
The video term is a rectified-flow prediction loss on future RGB latents~\cite{liu2022rectifiedflow}. The contact term is a weighted binary cross-entropy on the VCF readout (Section~\ref{sec:contact_readout}), and $\lambda_c$ balances the two terms.
Historical RGB and the supplied motion serve only as conditions, not as prediction targets.
Joint supervision ties contact localization to the same features that generate visual interaction.
During training, we vary the observation and prediction lengths and mix single-frame starts with longer observed histories.
The model thus learns to start from a single image and to use temporal context when it is available.
At inference, the model supports chunk-wise autoregressive rollout by reusing generated RGB frames as the observed history for the next window.
Appendix~\ref{sec:implementation} details the losses, sampling distribution, training configuration, and inference procedure.

\begin{table*}[!tb]
\centering
\scriptsize
\providecolor{rankfirst}{HTML}{F4A6A6}\providecolor{ranksecond}{HTML}{F9CB9C}\providecolor{rankthird}{HTML}{FFF2A8}
\setlength{\tabcolsep}{1.25pt}
\sbox{0}{%
\begin{tabular}{@{}l*{4}{r}@{\hspace{4pt}}*{4}{r}@{\hspace{4pt}}*{4}{r}@{\hspace{4pt}}*{4}{r}@{\hspace{4pt}}*{4}{r}@{}}
\toprule
 & \multicolumn{12}{c}{\textbf{Grippers}} & \multicolumn{8}{c}{\textbf{Dexterous hands}} \\
\cmidrule(lr){2-13}\cmidrule(lr){14-21}
 & \multicolumn{4}{c}{DROID~\cite{khazatsky2024droid}} & \multicolumn{4}{c}{HRDexDB-Robotiq~\cite{lim2026hrdexdb}} & \multicolumn{4}{c}{Real world} & \multicolumn{4}{c}{Xp-Teleop~\cite{ropedia2026xpteleop}} & \multicolumn{4}{c}{T-Rex~\cite{niu2026trex}} \\
\cmidrule(lr){2-5}\cmidrule(lr){6-9}\cmidrule(lr){10-13}\cmidrule(lr){14-17}\cmidrule(lr){18-21}
Method & \shortstack{PSNR\\$\uparrow$} & \shortstack{LPIPS\\$\downarrow$} & \shortstack{FVD\\$\downarrow$} & \shortstack{$\mathrm{IoU}_{\mathrm{ctrl}}$\\$\uparrow$} & \shortstack{PSNR\\$\uparrow$} & \shortstack{LPIPS\\$\downarrow$} & \shortstack{FVD\\$\downarrow$} & \shortstack{$\mathrm{IoU}_{\mathrm{ctrl}}$\\$\uparrow$} & \shortstack{PSNR\\$\uparrow$} & \shortstack{LPIPS\\$\downarrow$} & \shortstack{FVD\\$\downarrow$} & \shortstack{$\mathrm{IoU}_{\mathrm{ctrl}}$\\$\uparrow$} & \shortstack{PSNR\\$\uparrow$} & \shortstack{LPIPS\\$\downarrow$} & \shortstack{FVD\\$\downarrow$} & \shortstack{$\mathrm{IoU}_{\mathrm{ctrl}}$\\$\uparrow$} & \shortstack{PSNR\\$\uparrow$} & \shortstack{LPIPS\\$\downarrow$} & \shortstack{FVD\\$\downarrow$} & \shortstack{$\mathrm{IoU}_{\mathrm{ctrl}}$\\$\uparrow$} \\
\midrule
DreamDojo-14B~\cite{gao2026dreamdojo} & 19.9 & \cellcolor{rankthird}0.138 & 263 & 0.686 & \cellcolor{rankthird}18.5 & \cellcolor{ranksecond}0.197 & \cellcolor{ranksecond}276 & 0.711 & 18.6 & 0.208 & \cellcolor{rankfirst}251 & 0.607 & 14.1 & 0.396 & 398 & 0.570 & \cellcolor{ranksecond}23.3 & \cellcolor{rankthird}0.166 & \cellcolor{ranksecond}207 & 0.797 \\
IRASim~\cite{zhu2025irasim} & 15.1 & 0.369 & 759 & 0.423 & 13.1 & 0.423 & 1065 & 0.602 & 12.2 & 0.438 & 1051 & 0.401 & - & - & - & - & - & - & - & - \\
Ctrl-Adapter~\cite{lin2025ctrladapter} & 10.6 & 0.637 & 1917 & 0.692 & 11.6 & 0.589 & 1722 & 0.851 & 12.9 & 0.562 & 3188 & \cellcolor{ranksecond}0.794 & 11.1 & 0.587 & 2234 & 0.739 & 14.4 & 0.490 & 3387 & 0.718 \\
InterDyn~\cite{akkerman2024interdyn} & 18.7 & 0.286 & 419 & \cellcolor{rankthird}0.802 & 18.2 & 0.273 & 354 & \cellcolor{rankthird}0.861 & \cellcolor{rankthird}19.9 & 0.225 & 360 & \cellcolor{ranksecond}0.794 & \cellcolor{rankthird}14.7 & 0.458 & 611 & \cellcolor{rankthird}0.791 & 22.3 & 0.302 & 850 & \cellcolor{rankthird}0.846 \\
MVA~\cite{alzayer2026masked} & \cellcolor{rankthird}20.9 & \cellcolor{ranksecond}0.116 & 266 & \cellcolor{ranksecond}0.862 & \cellcolor{ranksecond}19.3 & 0.230 & 443 & \cellcolor{ranksecond}0.864 & \cellcolor{ranksecond}21.0 & \cellcolor{ranksecond}0.148 & \cellcolor{rankthird}299 & \cellcolor{rankthird}0.770 & \cellcolor{ranksecond}15.5 & \cellcolor{ranksecond}0.318 & \cellcolor{ranksecond}363 & \cellcolor{rankfirst}0.843 & \cellcolor{rankthird}22.6 & \cellcolor{ranksecond}0.153 & \cellcolor{rankthird}410 & \cellcolor{ranksecond}0.866 \\
DaS~\cite{gu2025das} & 16.2 & 0.278 & 634 & 0.540 & 16.2 & 0.273 & 575 & 0.629 & 18.2 & 0.217 & 310 & 0.585 & 13.6 & 0.382 & 591 & 0.563 & 20.1 & 0.179 & 879 & 0.651 \\
Ctrl-World~\cite{guo2025ctrl} & \cellcolor{ranksecond}22.1 & 0.252 & \cellcolor{ranksecond}230 & 0.792 & - & - & - & - & - & - & - & - & - & - & - & - & - & - & - & - \\
OSCAR~\cite{wu2026oscar} & 20.3 & 0.148 & \cellcolor{rankthird}237 & 0.744 & 18.0 & \cellcolor{rankthird}0.213 & \cellcolor{rankthird}294 & 0.727 & 18.9 & \cellcolor{rankthird}0.199 & \cellcolor{ranksecond}262 & 0.679 & 13.5 & 0.420 & \cellcolor{rankthird}396 & 0.683 & 21.1 & 0.212 & 421 & 0.772 \\
RynnWorld-Teleop~\cite{zhao2026rynnworld} & 16.2 & 0.289 & 697 & 0.516 & 11.5 & 0.569 & 1034 & 0.592 & 17.4 & 0.346 & 576 & 0.508 & 14.1 & \cellcolor{rankthird}0.369 & 709 & 0.602 & 19.0 & 0.247 & 984 & 0.634 \\
Cosmos3-Nano~\cite{nvidia2026cosmos3} & 17.2 & 0.271 & 322 & 0.651 & 15.1 & 0.321 & 544 & 0.596 & 14.6 & 0.415 & 683 & 0.384 & 13.4 & 0.382 & 675 & 0.495 & 17.8 & 0.203 & 1257 & 0.602 \\
\cmidrule{1-21}
\textbf{Ours} & \cellcolor{rankfirst}24.3 & \cellcolor{rankfirst}0.078 & \cellcolor{rankfirst}126 & \cellcolor{rankfirst}0.896 & \cellcolor{rankfirst}21.0 & \cellcolor{rankfirst}0.176 & \cellcolor{rankfirst}242 & \cellcolor{rankfirst}0.867 & \cellcolor{rankfirst}22.6 & \cellcolor{rankfirst}0.130 & 321 & \cellcolor{rankfirst}0.809 & \cellcolor{rankfirst}16.8 & \cellcolor{rankfirst}0.276 & \cellcolor{rankfirst}271 & \cellcolor{ranksecond}0.826 & \cellcolor{rankfirst}25.9 & \cellcolor{rankfirst}0.124 & \cellcolor{rankfirst}163 & \cellcolor{rankfirst}0.868 \\
\bottomrule
\end{tabular}
}
\ifdim\wd0>\textwidth
    \resizebox{\textwidth}{!}{\usebox{0}}
\else
    \usebox{0}
\fi
\caption{\textbf{Video prediction and controllability across robot embodiments.}
Prediction from the first real frame and recorded motion, using each method's input interface.
PSNR, LPIPS, and FVD measure video fidelity. $\mathrm{IoU}_{\mathrm{ctrl}}$ compares the robot mask segmented from the prediction by SAM~3~\cite{carion2026sam3} with the rendered control mask.
\colorbox{rankfirst}{Red}, \colorbox{ranksecond}{orange}, and \colorbox{rankthird}{yellow} denote 1st, 2nd, and 3rd per column. A dash indicates an unavailable interface or required input.}
\label{tab:transfer}
\end{table*}

\subsection{Visual Contact Field Readout}
\label{sec:contact_readout}

\resultclaim{We find that contact information is present in the video latent representation learned during human-only adaptation and can be recovered through a linear readout.}
Our \emph{VCF readout} maps existing DiT video-token features to a spatial contact field without adding contact tokens to the diffusion process (Figure~\ref{fig:method_overview}(b)).
The readout thus predicts contact from the same latent world-state representation that generates future video.
By default, the model receives no historical contact input and never feeds its contact predictions back as conditions.
Appendix~\ref{sec:contact_details} details the readout implementation.

\section{Experiments}
\label{sec:experiments}

We evaluate RobotZero on video prediction, controllability, contact and task outcome prediction, and offline policy ranking and rollout selection, and ablate its action representation.
These experiments test transfer from human interactions to robot motion and interaction outcomes across embodiments.

\begin{figure*}[!t]
    \centering
    \includegraphics[width=\textwidth]{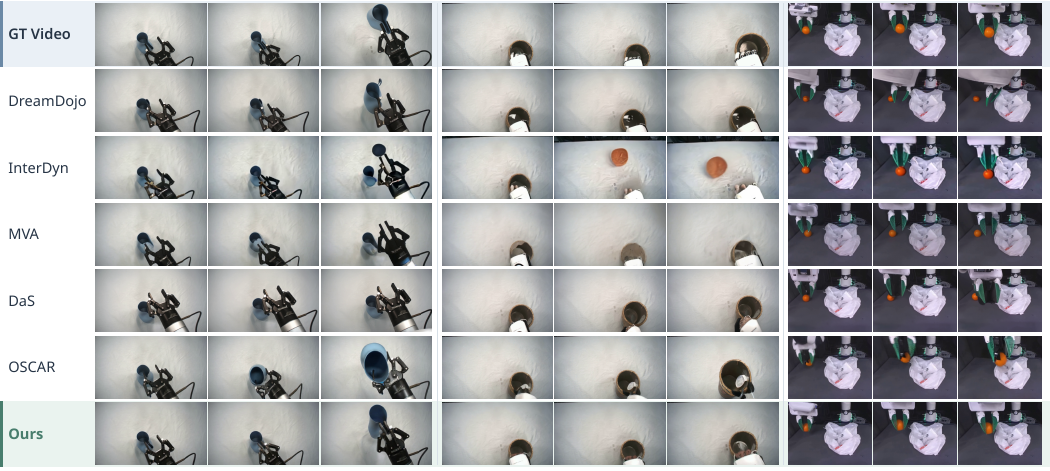}
    \caption{\textbf{Qualitative video prediction.}
    Sequences from HRDexDB-Robotiq, HRDexDB-Inspire, and our real-world Franka tri-gripper recordings (left to right). \href{https://jiayi-wu-leo.github.io/robotzero/}{\textcolor{blue}{\textbf{More examples and full videos on the project page.}}}}
    \label{fig:video_prediction}
\end{figure*}

\begin{figure}[tbp]
    \centering
    \includegraphics[width=\columnwidth]{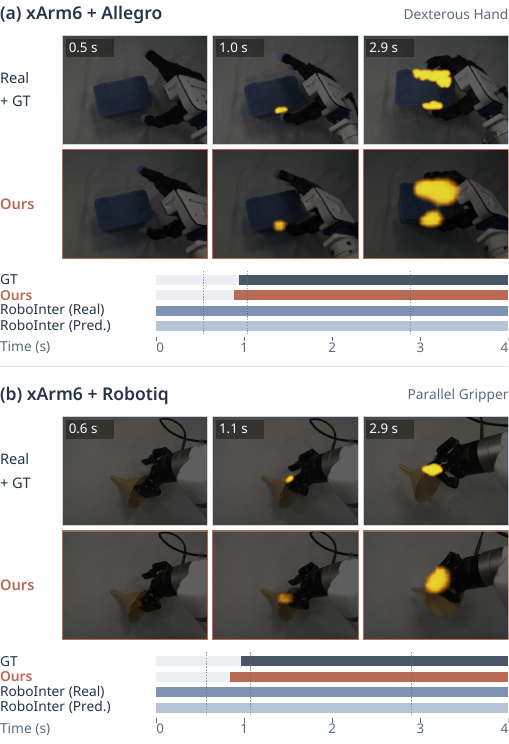}
    \caption{\textbf{Robot contact prediction on HRDexDB-Allegro and HRDexDB-Robotiq.}
    Reference (top) and predicted (bottom) RGB/contact, with timelines for reference, RobotZero, and RoboInter-VLM~\cite{robointer2026}.
    Color/gray denotes contact/no contact. \href{https://jiayi-wu-leo.github.io/robotzero/}{\textcolor{blue}{\textbf{More examples and full videos on the project page.}}}}
    \label{fig:qual_contact}
\end{figure}

\subsection{Datasets and Implementation Details}

Post-training uses HOT3D human interaction data~\cite{banerjee2024hot3d} with aligned RGB, hand geometry, and egocentric camera poses.
We compute contact supervision from 3D mesh sequences of the interacting hands and objects.
Robot data serve only for evaluation, never for parameter updates.
The robot video benchmark comprises 500 trajectories across five embodiments (Table~\ref{tab:transfer}).
DROID~\cite{khazatsky2024droid} provides Franka with Robotiq, HRDexDB~\cite{lim2026hrdexdb} provides xArm6 with Robotiq, and our real-world recordings provide Franka with a custom tri-gripper.
Xp-Teleop~\cite{ropedia2026xpteleop} provides G1 with Inspire hands, and T-Rex~\cite{niu2026trex} provides Vega-1 with Sharpa Wave hands.
For contact evaluation, we use HOT3D validation, ARCTIC subject s05~\cite{fan2023arctic}, HRDexDB with Robotiq or Allegro, and Xp-Teleop.
We evaluate task outcomes using xArm6 with Robotiq or Inspire hands in HRDexDB, and we evaluate policy performance using PandaOmron in RoboCasa365~\cite{nasiriany2026robocasa365} together with our real-world Franka tri-gripper recordings.

We post-train Cosmos3-Nano~\cite{nvidia2026cosmos3} only on human egocentric interactions for 20,000 steps, taking approximately 1.5 days on two NVIDIA H200 GPUs.
Appendix~\ref{sec:implementation} gives further implementation details.

\subsection{Video Prediction and Controllability}

Table~\ref{tab:transfer} compares video predictions conditioned on an initial observation and recorded robot motion.
Baselines include DreamDojo-14B~\cite{gao2026dreamdojo}, IRASim~\cite{zhu2025irasim}, Ctrl-Adapter~\cite{lin2025ctrladapter}, InterDyn~\cite{akkerman2024interdyn}, MVA~\cite{alzayer2026masked}, DaS~\cite{gu2025das}, Ctrl-World~\cite{guo2025ctrl}, OSCAR~\cite{wu2026oscar}, RynnWorld-Teleop~\cite{zhao2026rynnworld}, and Cosmos3-Nano~\cite{nvidia2026cosmos3}, each with its released interface.
We measure video fidelity with PSNR, LPIPS~\cite{zhang2018lpips}, and FVD, excluding the observed frame and computing FVD on 16 sampled frames per clip.
For controllability, SAM~3~\cite{carion2026sam3} segments the robot in the predicted RGB, and $\mathrm{IoU}_{\mathrm{ctrl}}$ measures the overlap between this mask and the mask projected from the supplied motion.
This metric evaluates body-motion following separately from contact localization.

Across five robot embodiments, RobotZero ranks first on 18 of 20 dataset--metric pairs in Table~\ref{tab:transfer}, without robot-specific parameter updates.
The only exceptions are real-world FVD and Xp-Teleop $\mathrm{IoU}_{\mathrm{ctrl}}$.
The ablation in Table~\ref{tab:ablation_rep} suggests that VGA contributes to this advantage.
Qualitatively, Figure~\ref{fig:video_prediction} shows sequences in which RobotZero better preserves manipulated-object shape and body--object configurations, whereas some baselines duplicate or distort objects.

\begin{table}[!tbp]
\centering
\footnotesize
\setlength{\tabcolsep}{2pt}
\providecolor{rankfirst}{HTML}{F4A6A6}\providecolor{ranksecond}{HTML}{F9CB9C}\providecolor{rankthird}{HTML}{FFF2A8}
\begin{tabular*}{\columnwidth}{@{\extracolsep{\fill}}lrrrr@{}}
\toprule
 & \multicolumn{2}{c}{Where} & \multicolumn{2}{c}{When} \\
\cmidrule(lr){2-3}\cmidrule(lr){4-5}
Method / Video & IoU$\uparrow$ & AUC$\uparrow$ & B.Acc$\uparrow$ & Onset$\uparrow$ \\
\midrule
\multicolumn{5}{@{}l}{\textbf{Human: HOT3D val + ARCTIC s05}} \\
Ours & \cellcolor{rankfirst}0.406 & \cellcolor{rankfirst}0.983 & \cellcolor{rankfirst}0.818 & \cellcolor{rankfirst}0.915 \\
EgoHOS~\cite{zhang2022egohos} (Pred.) & \cellcolor{rankthird}0.147 & \cellcolor{rankthird}0.702 & \cellcolor{rankthird}0.590 & \cellcolor{ranksecond}0.787 \\
Hands23~\cite{cheng2023hands23} (Pred.) & 0.124 & 0.620 & 0.529 & \cellcolor{rankthird}0.766 \\
HiCE~\cite{hice2026} (Pred.) & - & - & - & 0.553 \\
EgoHOS (GT) & \cellcolor{ranksecond}0.165 & \cellcolor{ranksecond}0.718 & \cellcolor{ranksecond}0.599 & \cellcolor{ranksecond}0.787 \\
Hands23 (GT) & 0.143 & 0.634 & 0.529 & \cellcolor{rankthird}0.766 \\
HiCE (GT) & - & - & - & 0.723 \\
\midrule
\multicolumn{5}{@{}l}{\textbf{HRDexDB: xArm6 + Robotiq}} \\
Ours & \cellcolor{rankfirst}0.134 & \cellcolor{rankfirst}0.967 & \cellcolor{rankfirst}0.609 & \cellcolor{rankfirst}0.237 \\
RoboInter-VLM~\cite{robointer2026} (Pred.) & - & - & \cellcolor{ranksecond}0.517 & \cellcolor{ranksecond}0.113 \\
RoboInter-VLM (GT) & - & - & \cellcolor{rankthird}0.509 & \cellcolor{ranksecond}0.113 \\
\midrule
\multicolumn{5}{@{}l}{\textbf{HRDexDB: xArm6 + Allegro}} \\
Ours & \cellcolor{rankfirst}0.096 & \cellcolor{rankfirst}0.964 & \cellcolor{rankfirst}0.677 & \cellcolor{rankfirst}0.340 \\
RoboInter-VLM~\cite{robointer2026} (Pred.) & - & - & \cellcolor{rankthird}0.508 & \cellcolor{ranksecond}0.062 \\
RoboInter-VLM (GT) & - & - & \cellcolor{ranksecond}0.520 & \cellcolor{rankthird}0.041 \\
\midrule
\multicolumn{5}{@{}l}{\textbf{Xp-Teleop: G1 + Inspire}} \\
Ours & - & - & \cellcolor{rankfirst}0.606 & \cellcolor{rankfirst}0.455 \\
RoboInter-VLM~\cite{robointer2026} (Pred.) & - & - & \cellcolor{ranksecond}0.547 & \cellcolor{ranksecond}0.273 \\
RoboInter-VLM (GT) & - & - & \cellcolor{rankthird}0.529 & \cellcolor{ranksecond}0.273 \\
\bottomrule
\end{tabular*}
\caption{\textbf{Quantitative comparison of contact prediction.}
Pred./GT denote baselines applied to RobotZero-predicted/ground-truth future video.
RoboInter-VLM predicts only contact timing (\emph{When}). Xp-Teleop (G1 + Inspire) provides only temporal contact ground truth.
AUC is the area under the ROC curve, B.Acc is balanced accuracy, and Onset is the fraction of eligible sequences (those that start without contact) whose predicted contact onset falls within 0.5\,s of the reference.
\colorbox{rankfirst}{Red}, \colorbox{ranksecond}{orange}, and \colorbox{rankthird}{yellow} denote 1st, 2nd, and 3rd per column within each block. A dash denotes undefined metrics.
Appendix~\ref{sec:contact_details} details metric definitions.}
\label{tab:contact}
\end{table}

\subsection{Contact Prediction}

Beyond motion following, we evaluate contact location and timing.
Table~\ref{tab:contact} and Figure~\ref{fig:qual_contact} evaluate contact prediction on human hands and on three robot embodiments with contact ground truth.
On human data, we compare against the hand-contact detectors EgoHOS~\cite{zhang2022egohos}, Hands23~\cite{cheng2023hands23}, and HiCE~\cite{hice2026}. On robot data, the baseline is RoboInter-VLM~\cite{robointer2026}, a VLM that answers per-frame contact queries.
We run every baseline on both ground-truth future videos and RobotZero-predicted videos (Appendix~\ref{sec:contact_details}).

RobotZero predicts contact more accurately than these specialized pipelines while jointly generating future RGB and contact.
On human hands, it improves both spatial localization and contact timing.
On all three robot embodiments, it predicts contact timing more accurately than RoboInter-VLM, even when RoboInter-VLM sees the ground-truth future video.
Figure~\ref{fig:qual_contact} shows the same trend.
For both Allegro and Robotiq, predicted contact regions appear near the reference interaction sites as contact begins, and the predicted timelines track the change from non-contact to contact more closely than RoboInter-VLM's.
Together, these results suggest that video-token features encode spatial and temporal interaction cues that our contact readout can recover directly.

\begin{figure*}[!t]
    \centering
    \begin{subfigure}[b]{0.485\textwidth}
        \centering
        \includegraphics[width=0.90\linewidth]{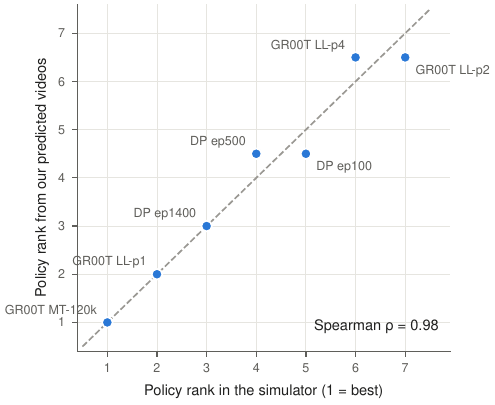}
        \caption{Policy ranking in simulation.}
        \label{fig:policy_rank_sim}
    \end{subfigure}
    \hfill
    \begin{subfigure}[b]{0.485\textwidth}
        \centering
        \includegraphics[width=\linewidth]{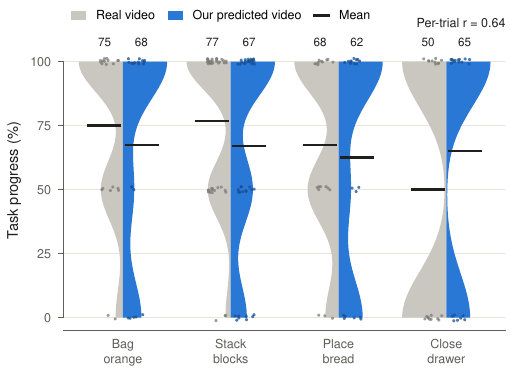}
        \caption{Task progress in the real world.}
        \label{fig:realworld_progress}
    \end{subfigure}
    \captionsetup{belowskip=18pt}
    \caption{\textbf{Evaluating behavior from predicted videos.}
    (a) Simulator versus predicted-video policy ranks. Rank 1 is best, and ties receive average ranks.
    (b) GPT-6 task-progress scores from paired real (gray) and predicted (blue) videos across four tasks.
    Half-violins show distributions, dots denote evaluation windows, and black ticks mark means. The plotted Pearson correlation is computed across paired windows.
    Appendix~\ref{sec:record} details protocols.}
    \label{fig:policy_rank}
\end{figure*}

\subsection{Task Outcome Prediction}
\label{sec:task_outcome}

Beyond visual fidelity and contact accuracy, a useful world model must preserve whether an action sequence succeeds or fails.
Table~\ref{tab:task_outcome} in Appendix~\ref{sec:record} examines this property on HRDexDB-Robotiq and HRDexDB-Inspire.
We keep only clips whose outcomes a GPT-6 VLM judge correctly recognizes in real video, and on these clips we compare the judge's verdicts on generated videos with the reference outcomes.

RobotZero achieves the highest accuracy and balanced accuracy among the compared models on both embodiments.
Both scores exceed chance, suggesting that the generated videos retain success and failure information across gripper and dexterous-hand interactions.
This outcome fidelity, in turn, motivates using predicted videos to compare policies and select among candidate rollouts.
Appendix~\ref{sec:record} details clip filtering and available predictions.

\begin{figure*}[!t]
    \centering
    \begin{subfigure}[t]{0.485\textwidth}
        \centering
        \includegraphics[width=\linewidth]{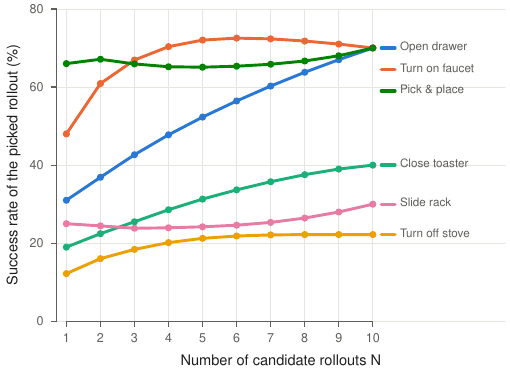}
        \caption{Success versus candidate count.}
        \label{fig:policy_select_curve}
    \end{subfigure}
    \hfill
    \begin{subfigure}[t]{0.485\textwidth}
        \centering
        \includegraphics[width=\linewidth]{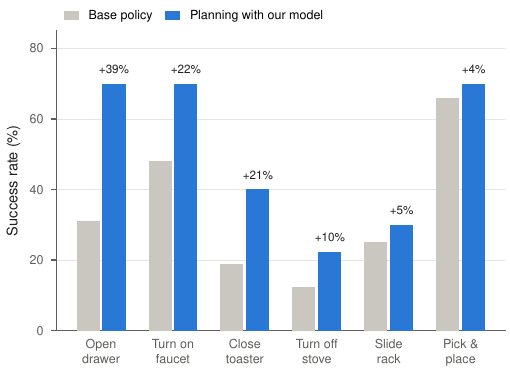}
        \caption{Uniform versus model-ranked selection.}
        \label{fig:policy_select}
    \end{subfigure}
    \captionsetup{belowskip=18pt}
    \caption{\textbf{Offline best-of-$N$ rollout selection on RoboCasa365.}
    (a) Each point averages selection outcomes over all size-$N$ subsets of ten recorded candidates per scene, then across scenes.
    (b) Uniform selection ($N=1$, ``Base policy'') versus model-ranked selection ($N=10$). Bar annotations denote gains in percentage points.
    Both panels use the same six tasks, and the same recorded candidate pools (Appendix~\ref{sec:record}).}
    \label{fig:policy_selection}
\end{figure*}

\subsection{Policy Ranking and Rollout Selection}
\label{sec:scoring}

We evaluate policy ranking and candidate selection through offline replay on RoboCasa365, and task progress on real-world recordings.
In each case, RobotZero first forecasts videos from initial observations and recorded body motion, and a GPT-6 judge then evaluates the predicted outcomes.
We compare these verdicts with simulator success labels or, for real-world recordings, with judge scores on the real videos.

Figure~\ref{fig:policy_rank}\subref{fig:policy_rank_sim} compares policy rankings on six tasks and their corresponding evaluation windows (Appendix~\ref{sec:record}).
On these tasks, rankings inferred from predicted videos closely match those obtained from the simulator, suggesting that RobotZero retains outcome information useful for policy comparison.

Figure~\ref{fig:policy_rank}\subref{fig:realworld_progress} extends this evaluation to task progress on four real-world manipulation tasks.
Scores from predicted and real videos show positive correspondence, indicating that RobotZero also retains information about partial completion beyond binary success.

\begingroup
\clubpenalty=10000
Figure~\ref{fig:policy_selection} compares recorded candidates from the same policy and initial scene.
On the six tasks (Appendix~\ref{sec:record}), selecting the highest-scored candidate from the full pool improves recorded success over uniform selection, identifying promising actions already in the policy's pool.
The curves in Figure~\ref{fig:policy_selection}\subref{fig:policy_select_curve} do not rise monotonically: a larger pool offers more alternatives, but its benefit depends on how reliably the judge can compare the candidates' predicted outcomes.
Appendix~\ref{sec:record} provides the task, window, and selection protocols.
\par
\endgroup

\begin{table}[!htbp]
\centering
\footnotesize
\setlength{\tabcolsep}{1.4pt}
\setlength{\aboverulesep}{1pt}
\setlength{\belowrulesep}{1pt}
\begin{tabular*}{\columnwidth}{@{\extracolsep{\fill}}l*{6}{r}@{}}
\toprule
 & \multicolumn{3}{c}{Grippers} & \multicolumn{3}{c}{Dexterous hands} \\
\cmidrule(lr){2-4}\cmidrule(lr){5-7}
Representation & PSNR$\uparrow$ & LPIPS$\downarrow$ & $\mathrm{IoU}_{\mathrm{ctrl}}\uparrow$ & PSNR$\uparrow$ & LPIPS$\downarrow$ & $\mathrm{IoU}_{\mathrm{ctrl}}\uparrow$ \\
\midrule
Hand skeleton & 20.6 & 0.154 & 0.74 & 19.0 & 0.225 & 0.76 \\
3D tracks & 21.1 & 0.147 & 0.78 & 18.9 & 0.226 & 0.77 \\
\cmidrule{1-7}
\textbf{VGA (ours)} & \textbf{22.6} & \textbf{0.129} & \textbf{0.86} & \textbf{21.4} & \textbf{0.200} & \textbf{0.85} \\
\bottomrule
\end{tabular*}
\caption{\textbf{Action representation ablation.}
Scores are averaged equally over datasets in each group:
Grippers combine DROID, HRDexDB-Robotiq, and Real world. Dexterous hands combine Xp-Teleop and T-Rex.
Best results are in bold.
Protocols and full metrics are in Appendix~\ref{sec:record}.
\href{https://jiayi-wu-leo.github.io/robotzero/}{\textcolor{blue}{\textbf{Full videos are available on the project page.}}}}
\label{tab:ablation_rep}
\end{table}

\subsection{Ablation Study}
\label{sec:ablation}

Table~\ref{tab:ablation_rep} compares VGA with hand skeletons and 3D tracks under a shared architecture and post-training recipe.
Averaged over the datasets in each group, VGA achieves the best PSNR, LPIPS, and $\mathrm{IoU}_{\mathrm{ctrl}}$ for both grippers and dexterous hands.
These joint gains in frame-level fidelity and motion following suggest that the model benefits from receiving projected body geometry as context.
Appendix~\ref{sec:record} details the protocols and full metrics.

\section{Conclusion}

We present RobotZero, a pretrained video model adapted only on human egocentric interactions for embodiment-agnostic robot world modeling.
By treating humans as one embodiment among many, we express human and robot interactions through a shared observation, action, and contact interface.
Within this interface, dense VGA and observing-camera trajectories jointly describe motion, and a VCF readout extracts contact from video tokens.
\resultclaim{With this interface, RobotZero transfers across embodiments: it predicts future RGB and contact from robot motion without robot-specific parameter updates.}
These predictions can support offline policy ranking and rollout selection.
One current limitation is that VGA encodes body motion only within the observing camera's field of view.
The model therefore cannot condition explicitly on actions outside that view, and Appendix~\ref{sec:limitations} discusses further limitations.

\flushbottom
{
    \small
    \setlength{\bibsep}{0pt}
    \bibliographystyle{references}
    \bibliography{related_work}
}

\clearpage
\appendix
\setcounter{table}{0}
\renewcommand{\thetable}{A\arabic{table}}
\begingroup
\color{blue}
\hypersetup{urlcolor=blue}
\urlstyle{same}
\section*{Video Results}
We encourage readers to visit our
\href{https://jiayi-wu-leo.github.io/robotzero/}{project page}
for video prediction comparisons on a diverse set of robot embodiments, together with control ablations and contact comparisons.

\textbf{Embodiments:}
xArm6 + Robotiq 2F-85;
xArm6 + Allegro Hand;
xArm6 + Inspire hand;
Dexmate Vega-1 + Sharpa hands;
Franka + tri-gripper;
Franka + Robotiq 2F-85;
Unitree G1 + Inspire hands;
Human hands.
\par\endgroup
\vspace{12pt}

\section{Implementation and Reproducibility}
\label{sec:implementation}

\subsection{Training Configuration and Human Data}
\label{sec:training_configuration}

The configuration below specifies human-only post-training of the pretrained Cosmos3-Nano backbone.
Post-training uses low-rank adaptation (LoRA) on generation-attention Q/K/V/O projections, together with updates to the visual input and output projections, camera-input projection, and contact head.

\begin{table}[!htbp]
\centering\small
\setlength{\tabcolsep}{3pt}
\begin{tabular}{@{}p{0.46\linewidth}p{0.49\linewidth}@{}}
\toprule
Parameter & Setting\\
\midrule
Foundation / video codec & Cosmos3-Nano / Wan 2.2 VAE\\
Temporal / spatial compression & 4 / 16, with $2\times2$ patchify\\
Training canvas & $640\times640$\\
Robot canvases & $832\times480$; $736\times544$\\
Training windows & $21,25,\ldots,149$ frames\\
Post-training budget & 20,000 steps\\
Per-GPU batch size & 1\\
Post-training text conditioning & None\\
Hardware / training time & Two H200 GPUs / approximately 1.5 days\\
Single-frame branch probability & 0.5, plus random-history branch\\
LoRA rank / alpha & 64 / 128, generation Q/K/V/O\\
Additional updates & Visual input/output projections; camera-input projection; contact head\\
Contact subcells / spatial stride & $2\times2$ / 16 pixels\\
Contact BCE weight / positive weight & 0.5 / 5\\
Contact initial bias & $\operatorname{logit}(0.03)$\\
Contact-head optimization & Joint with video prediction\\
Precision / random seed & bfloat16 / 42 for training\\
\bottomrule
\end{tabular}
\caption*{\textbf{Post-training and inference configuration.}
Contact-grid sizes are height $\times$ width: $40\times40$ on the $640\times640$ canvas and $30\times52$ on the $832\times480$ (width $\times$ height) canvas.}
\end{table}

We use AdamW with a peak learning rate of $1\times10^{-4}$.
At inference, we use UniPC with 30 sampling steps, a time-shift factor of 5.0, and a guidance scale of 1.0.
The frame-rate condition follows each preprocessed input clip.

Human-only post-training uses HOT3D egocentric interaction videos with aligned RGB, hand and object meshes, and observing-camera poses.
Contact supervision is computed from the hand--object mesh sequences.
Robot recordings are used for evaluation without robot-specific parameter updates.

\subsection{Trainable Modules and Visual Tokenization}
\label{sec:visual_tokenization}

RGB and VGA use separate parameter-free patchification paths followed by a shared trainable input projection.
The trainable output projection predicts latent velocity.
A parameter-free step unpatchifies it, and sampling then produces clean latents for the frozen VAE decoder.
Contact is read from the final DiT hidden states before the video output projection.
In Figure~\ref{fig:method_overview}, square corners denote data and rounded boxes denote computational modules.
Patchify and Unpatchify include trainable projections and carry flame markers.
The camera-input projection, DiT LoRA, and contact readout are also updated during post-training, while the VAE encoder and decoder remain frozen.
Sampling iterations are omitted from the diagram.
The following sections detail temporal alignment, loss masking, and observation sampling.

\subsection{Camera Encoding and Temporal Alignment}
\label{sec:camera_alignment}

The observing-camera pose $C_t\in SE(3)$ maps camera coordinates into a fixed reference frame.
Consecutive poses give the relative-camera condition
\begin{align}
    \Delta C_t&=C_t^{-1}C_{t+1},\\
    A_t^C&=[\operatorname{trans}(\Delta C_t),
           \operatorname{rot6d}(\Delta C_t)].
    \label{eq:camera}
\end{align}
The three translation and six rotation scalars encode six geometric degrees of freedom.
A stationary camera uses an identity relative transform: its translation is zero, but its continuous rotation representation is not an all-zero vector.
Latent frame zero corresponds to pixel frame zero, and latent frame $j\geq1$ covers pixel frames $4j-3$ through $4j$.
The VGA and RGB streams share temporal coordinates.

\subsection{Training Objective}
\label{sec:training_objective}

For RGB latent $z$, Gaussian noise $\epsilon$, noise level $\sigma$, and binary future mask $m$, rectified-flow training~\cite{liu2022rectifiedflow} uses
\begin{align}
    z_\sigma&=(1-m)\odot z+
        m\odot((1-\sigma)z+\sigma\epsilon),\\
    \mathcal L_{\mathrm{video}}
        &=\E\!\left[\frac{1}{Z}
        \|m\odot(v_\theta(z_\sigma,\sigma;c)-(\epsilon-z))\|_2^2\right].
    \label{eq:loss}
\end{align}
Here $c$ contains the clean conditions, and $Z$ is the number of entries in the full target tensor.
Only the noisy future RGB positions contribute error, while the mean includes the zero-error conditioned positions.
The joint adaptation objective uses contact weight $\lambda_c=0.5$.

\subsection{Window and Observation Sampling}
\label{sec:horizon}
A window contains $W=4n+1$ pixel frames, matching the video tokenizer's temporal compression.
During training, we sample $W\in\{21,25,\ldots,149\}$ and an observed prefix of length $K$:
\begin{equation}
    p(K\mid W)=\tfrac12\delta_{K,1}
        +\tfrac12p_{\mathrm{hist}}(K\mid W),
    \qquad p_{\mathrm{hist}}\propto(W-K)/4.
    \label{eq:sampling}
\end{equation}
The second branch has support $K\in\{1,5,\ldots,W-4\}$.
With probability 0.5, we fix the observation to a single frame; otherwise, we sample the observed prefix with probability proportional to the prediction horizon.
The model uses noise-free history and one shared noise level for the future RGB frames.
VGA remains clean throughout.
Post-training uses no text conditioning.

\section{Contact Supervision and Evaluation}
\label{sec:contact_details}

\subsection{Camera-Aligned Contact Supervision}
\label{sec:contact_supervision}

VCF expresses contact in the observing camera's coordinate frame, aligned with RGB and VGA.
We construct its supervision by projecting contacting regions of the manipulated object's surface into the image.
Hand vertices enter geometric contact at distances up to 5\,mm and leave beyond 10\,mm.
A soft confidence transition occupies this interval.
Object-surface samples within 1\,cm of contacting vertices form the contact patch.
We merge contact from both hands.
We splat samples with a Gaussian standard deviation of $1.2$ times the projected sample spacing, clamped to 6--32 image pixels on the $640$-pixel reference canvas.
Overlapping splats are combined by their maximum value.
We then lightly blur the result at a 3-pixel scale and clip it to one.
Table surfaces (furniture) are excluded because this construction does not treat them as manipulated objects.
The maps encode an annotation-derived geometric contact proxy, not force.

We area-pool labels to the contact grid.
The first latent frame uses the first image's label; each later latent frame averages the labels of its four corresponding image frames.

\subsection{Readout and Joint Training}
\label{sec:contact_readout_details}

Each RGB token spans $32\times32$ image pixels.
Its linear readout predicts $S^2$ logits with $S=2$, giving four subcells and a 16-pixel contact grid.
For token $u$ at latent time $j$, the readout acts on hidden state $h_{j,u}$ from the final DiT block, before the video output projection:
\begin{equation}
    \widehat y_{j,u}
    =\operatorname{sigmoid}(\mathbf{A}_h h_{j,u}+b_h).
    \label{eq:contact_head}
\end{equation}
Each output vector predicts a local patch, and the patches form the VCF.
For target confidences $y_i$ and predictions $\widehat y_i$ over future RGB cells $\Omega$, the weighted binary cross-entropy with positive weight $w_+=5$ is
\begin{equation}
    \mathcal L_{\mathrm{contact}}=-\frac{1}{|\Omega|}
    \sum_{i\in\Omega}\left[w_+y_i\log\widehat y_i+
    (1-y_i)\log(1-\widehat y_i)\right].
    \label{eq:contact_loss}
\end{equation}
The readout bias starts at $\operatorname{logit}(0.03)$ to reflect sparse positives.
At inference, the head reads the conditional branch of the final denoising evaluation and adds no video tokens.
No heatmap is encoded as a conditioning stream or placed in the observed history.
The head is optimized jointly with video prediction during human-data post-training.
Human geometry provides training labels.
We use robot ground-truth contact only for evaluation.

\subsection{Evaluation Data and Metrics}
\label{sec:contact_metrics}

The contact evaluation in Table~\ref{tab:contact} covers human hands from HOT3D and ARCTIC subject s05, as well as three robot embodiments from HRDexDB-Robotiq, HRDexDB-Allegro, and Xp-Teleop.
For the Human results, we pool all evaluation samples from HOT3D and ARCTIC and report the mean over the combined sample set.
Spatial reference maps derive from geometric contact between hand/gripper meshes and manipulated-object surfaces.
Xp-Teleop instead provides tactile signals, which we convert to temporal contact labels by taking the maximum normalized signal across both hands and thresholding it at 0.2; it has no image-space contact reference.
Spatial scores are IoU after binarization at 0.5 and pairwise AUC of predicted heat values.
For AUC, reference values above 0.5 define positive pixels and values below 0.1 define negative pixels, with at most 2,000 sampled pixels per class per frame; intermediate-confidence pixels are excluded.
Temporal scores are frame-pooled balanced accuracy and Onset@0.5s, the fraction of eligible sequences whose predicted onset is within 0.5\,s of the reference.
Onset accuracy includes only sequences that begin without contact and later make contact.
A missing predicted onset counts as a miss.

\subsection{Baseline Interfaces}
\label{sec:contact_baselines}

EgoHOS supplies a contact-boundary mask as its heatmap. An area above 0.05\% indicates contact, using the same area rule as our heat output.
Hands23 supplies per-hand object-contact state and a contacted-object mask near the hand.
HiCE supplies touch-onset frames only, while RoboInter-VLM answers per-frame gripper-contact yes/no without a heat map.
Metrics without the required labels or outputs are marked with a dash.
Each detector processes generated or real future video at matched frame times, crop, and resolution.
The real-video input exposes the true future and is a privileged diagnostic.
Human-hand detectors are omitted on robots because their hand-detection stage fails there. HiCE uses Hands23 boxes.

\begingroup
\makeatletter
\renewcommand{\paragraph}{\@startsection{paragraph}{4}{\z@}
  {1.5ex \@plus .5ex \@minus .2ex}{-1em}{\normalfont\normalsize\bfseries}}
\makeatother
\section{Evaluation Protocols}
\label{sec:record}
\label{sec:short_robot_protocol}

\subsection{Video Prediction and Baseline Inputs}
\label{sec:video_protocol}

\paragraph{Video data and metrics.}
Table~\ref{tab:transfer} uses the five-embodiment robot video benchmark described in Section~\ref{sec:experiments}.
It covers DROID (Franka + Robotiq 2F-85), HRDexDB-Robotiq (xArm6 + Robotiq 2F-85), our real-world recordings (Franka + custom tri-gripper), Xp-Teleop (G1 + Inspire), and T-Rex (Vega-1 + Sharpa Wave).
Predictions are evaluated over four-second windows.
Scores exclude the initial observation and compare predictions with the real video at matched times.
FVD uses the I3D extractor with 16 frames per clip.
Control overlap compares SAM~3 robot segmentation in predicted RGB with the projected body mask. It is not a contact metric.

\paragraph{Conditioning interfaces.}
IRASim uses end-effector motion, Ctrl-Adapter uses normal and segmentation controls, InterDyn uses a manipulator mask, MVA uses shaded body renders, and Diffusion as Shader uses tracks extracted from the body render.
OSCAR receives a 2D kinematic skeleton, and RynnWorld-Teleop receives the benchmark's depth-coded 2D hand-skeleton representation.
Our model uses camera-aligned body normals and camera-motion conditions.
VGA frames contain only the robot, without future objects or object-dependent occlusion.
The OpenGL-to-OpenCV conversion flips the appropriate normal components within the foreground mask, leaving the background black.

DreamDojo's latent actions are extracted from the real future video, providing information beyond a pre-execution action sequence.
Ctrl-World requires the three DROID camera views and has no reported row on the other suites.
Cosmos3-Nano uses its native forward-dynamics action interface; DROID belongs to its training distribution.
On DROID, it receives the official multi-view canvas and is scored on the evaluated exterior-camera tile, resized from the generated $320\times181$ tile.
These are comparisons of the released interfaces, with their respective input information.

\subsection{Short-Horizon Task Outcome Evaluation}
\label{sec:outcome_protocol}

\begin{table}[!htbp]
\centering
\footnotesize
\setlength{\tabcolsep}{2pt}
\providecolor{rankfirst}{HTML}{F4A6A6}\providecolor{ranksecond}{HTML}{F9CB9C}\providecolor{rankthird}{HTML}{FFF2A8}
\begin{tabular}{@{}lrrrr@{}}
\toprule
 & \multicolumn{2}{c}{\shortstack{HRDexDB\\Robotiq}} & \multicolumn{2}{c}{\shortstack{HRDexDB\\Inspire}} \\
\cmidrule(lr){2-3}\cmidrule(lr){4-5}
Method & Acc$\uparrow$ & B.Acc$\uparrow$ & Acc$\uparrow$ & B.Acc$\uparrow$ \\
\midrule
DreamDojo-14B~\cite{gao2026dreamdojo} & 0.63 & 0.63 & 0.71 & 0.71 \\
IRASim~\cite{zhu2025irasim} & 0.45 & 0.46 & - & - \\
Ctrl-Adapter~\cite{lin2025ctrladapter} & 0.63 & 0.63 & 0.58 & 0.58 \\
InterDyn~\cite{akkerman2024interdyn} & \cellcolor{rankthird}0.67 & \cellcolor{rankthird}0.66 & 0.70 & 0.71 \\
MVA~\cite{alzayer2026masked} & 0.49 & 0.49 & \cellcolor{rankthird}0.75 & \cellcolor{rankthird}0.75 \\
DaS~\cite{gu2025das} & 0.53 & 0.53 & 0.52 & 0.52 \\
OSCAR~\cite{wu2026oscar} & \cellcolor{ranksecond}0.72 & \cellcolor{ranksecond}0.73 & \cellcolor{ranksecond}0.79 & \cellcolor{ranksecond}0.79 \\
RynnWorld-Teleop~\cite{zhao2026rynnworld} & 0.41 & 0.42 & 0.51 & 0.52 \\
Cosmos3-Nano~\cite{nvidia2026cosmos3} & 0.47 & 0.47 & 0.46 & 0.46 \\
\shortstack[l]{Cosmos3-Nano-\\Sim-Transfer~\cite{nvidia2026cosmos3}$^\dagger$} & 0.59 & 0.59 & 0.71 & 0.72 \\
\cmidrule{1-5}
\textbf{Ours} & \cellcolor{rankfirst}0.74 & \cellcolor{rankfirst}0.74 & \cellcolor{rankfirst}0.81 & \cellcolor{rankfirst}0.81 \\
\bottomrule
\end{tabular}
\caption{\textbf{Task outcome prediction.}
Accuracy and balanced accuracy of video-judged outcomes against reference labels on four-second clips.
\colorbox{rankfirst}{Red}, \colorbox{ranksecond}{orange}, and \colorbox{rankthird}{yellow} denote 1st, 2nd, and 3rd per column. A dash denotes an unavailable interface.
$^\dagger$Official transfer model with our control inputs, excluded from ranking.
Appendix~\ref{sec:record} details the evaluation protocol.}
\label{tab:task_outcome}
\end{table}

\paragraph{Clip screening.}
We screen clips using GPT-6's success/failure judgments on the real videos, with the same frame sampling and prompt used for generated-video evaluation.
A clip is retained for Table~\ref{tab:task_outcome} only if the real-video verdict agrees with its reference label.

\paragraph{Outcome judging.}
Each prediction starts from the corresponding real first frame and recorded motion.
RobotZero does not use text conditioning during generation.
The judge sees 16 uniformly sampled frames at 768-pixel resolution and answers the same forced-choice success/failure question for real and generated video.
Accuracy compares the generated-video verdict with the reference label; balanced accuracy averages success-class and failure-class accuracy.
IRASim has no interface for the Inspire hand and is marked with a dash.
The official Cosmos3-Nano-Sim-Transfer model receives our control inputs as an ablation and is excluded from the rank colors.

\subsection{Offline Policy Evaluation and Ranking}
\label{sec:policy_protocol}

\paragraph{Recorded trajectories and prediction windows.}
Figures~\ref{fig:policy_rank}\subref{fig:policy_rank_sim} and~\ref{fig:policy_selection} use RoboCasa365 PandaOmron trajectories, the left agent camera, simulator camera calibration, RobotZero predictions, and GPT-6 judgments of predicted RGB.
We executed and recorded the policy trajectories before this evaluation.
The model receives the recorded future body motion.
The experiments evaluate offline reconstruction and reranking of those trajectories.
They do not measure newly executed choices made from nominal commands before observing future motion.

Prediction windows last four or twelve seconds.
Reference success denotes whether the simulator had reported success by the end of the window, including events preceding the window.

\paragraph{Policy ranking.}
Figure~\ref{fig:policy_rank}\subref{fig:policy_rank_sim} uses seven policy variants: GR00T LL-p1, LL-p2, LL-p4, and MT-120k, plus diffusion-policy variants ep100, ep500, and ep1400.
Each task--policy cell has 12 episodes, giving 504 episodes over six tasks.
Success rates are averaged equally across tasks for each policy, then converted to ranks; ties receive their mean rank.
The tasks are closing the toaster door, placing a toasted item on a plate, opening the stand-mixer head, sliding the dishwasher rack, opening a cabinet, and moving an object from a drawer to the counter.

\subsection{Real-World Task Progress}

\label{sec:realworld_progress}
Figure~\ref{fig:policy_rank}\subref{fig:realworld_progress} evaluates Franka with a custom tri-gripper on four tasks: bagging an orange, stacking blocks, placing bread, and closing a drawer.
The 101 evaluation windows come from 81 recorded episodes, with 20, 41, 20, and 20 windows per task, respectively.
Stacking contributes 41 windows from 21 episodes because each release is evaluated separately.
Each prediction uses the real first frame, recorded VGA, and static camera poses for a four-second window.
GPT-6 Astra independently scores 24 sampled frames from each real and predicted video.
Progress is the fraction of rubric stages completed: the first three tasks have two stages, and closing a drawer has one.
Thus the real-video scores are judge assessments rather than sensor-measured ground truth.
The plotted Pearson correlation is computed across paired windows; dots are jittered window scores, and black ticks and top annotations give the means.
The scores assess replays of recorded motion, and the judge receives RGB without VCF heatmaps.

\subsection{Candidate Rollout Selection}
\label{sec:rollout_selection_protocol}

We use the same recorded-motion prediction protocol as in the policy-ranking experiment.
Both panels of Figure~\ref{fig:policy_selection} use a separate six-task set: opening a drawer, turning on the sink faucet, closing the toaster door, turning off the stove, sliding the dishwasher rack, and moving an object from the counter to the stove.
There are 590 candidates in 59 scene groups, with ten candidates from the same policy and original scene seed per group.
Turning off the stove contributes nine groups, and each other task contributes ten.
All candidate-rollout prediction windows are four seconds.
For each $N$, we evaluate every size-$N$ subset.
The judge-based selection key picks one candidate per subset.
We average recorded success within each scene and then across scenes within each task; aggregate curves average tasks equally.
Thus $N=1$ is uniform selection from the pool, and $N=10$ selects from the complete pool.

The selection key is lexicographic: judged success, physical realism, success probability, visually judged end-effector contact, then the earlier candidate index.
Success probability is the judge's confidence for a success verdict and one minus confidence for a failure verdict.
The contact term is judged from RGB; the VCF readout heatmap is not an input to these evaluations.
The bar annotations report percentage-point differences, rather than relative percentage gains.

\subsection{Action Representation Ablation}
\label{sec:ablation_protocol}

\begin{table}[t]
\centering
\footnotesize
\setlength{\tabcolsep}{2pt}
\begin{tabular*}{\columnwidth}{@{\extracolsep{\fill}}lrrrrr@{}}
\toprule
Representation & PSNR$\uparrow$ & SSIM$\uparrow$ & LPIPS$\downarrow$ & FVD$\downarrow$ & $\mathrm{IoU}_{\mathrm{ctrl}}\uparrow$ \\
\midrule
\multicolumn{6}{c}{\textbf{Grippers}} \\
\midrule
Hand skeleton & 20.6 & 0.880 & 0.154 & 270 & 0.74 \\
3D tracks & 21.1 & 0.882 & 0.147 & 255 & 0.78 \\
\textbf{VGA (ours)} & \textbf{22.6} & \textbf{0.893} & \textbf{0.128} & \textbf{229} & \textbf{0.86} \\
\midrule
\multicolumn{6}{c}{\textbf{Dexterous hands}} \\
\midrule
Hand skeleton & 19.0 & 0.658 & 0.225 & 240 & 0.76 \\
3D tracks & 18.9 & 0.659 & 0.226 & 247 & 0.77 \\
\textbf{VGA (ours)} & \textbf{21.4} & \textbf{0.691} & \textbf{0.200} & \textbf{217} & \textbf{0.85} \\
\bottomrule
\end{tabular*}
\caption{\textbf{Complete action representation ablation.}
All five metrics are averaged equally over the datasets in each group defined in Table~\ref{tab:ablation_rep}.
FVD is the mean of dataset-level FVD scores.
The best result within each group and metric is bold.}
\label{tab:ablation_rep_full}
\end{table}

\paragraph{Training and evaluation.}
We post-train the three variants in Table~\ref{tab:ablation_rep} separately on human data with the same architecture, optimization settings, and post-training recipe, changing only the action representation.
All three variants use the same evaluation windows from DROID, HRDexDB-Robotiq, our real-world recordings, Xp-Teleop, and T-Rex, with no missing predictions.
Prediction uses the real first frame and recorded motion for the same four-second windows.
All variants use the same manifest-provided robot masks for control IoU, rather than the foreground of their own control representation.

\paragraph{Aggregation.}
Tables~\ref{tab:ablation_rep} and~\ref{tab:ablation_rep_full} report unweighted means of dataset-level scores.
The Grippers group comprises DROID, HRDexDB-Robotiq, and Real world; the Dexterous-hands group comprises Xp-Teleop and T-Rex.
Each dataset receives equal weight regardless of its window count.
The reported FVD is the mean of dataset-level FVD scores, not FVD recomputed from pooled video features.

\paragraph{Representation coverage.}
The skeleton interface uses the 20-landmark human-hand topology from training, mapped to robot end effectors.
Parallel grippers use two fingers.
The tracking interface covers the end effector and arm, assigning their mesh surfaces fixed colors derived from their first-frame $(x,y,1/z)$ coordinates~\cite{gu2025das}.
The skeleton interface omits the arm.
The DROID alternative controls also omit the wrist camera.
VGA can include the full visible robot surface.
The comparison therefore evaluates complete motion interfaces with different body coverage, rather than isolating surface-normal orientation or sparsity alone.
Table~\ref{tab:ablation_rep_full} reports all five metrics, with VGA leading both group averages.
The aggregate FVD advantage does not hold on every individual dataset: tracking colors yield the lowest FVD on Real world, and skeletons yield the lowest FVD on Xp-Teleop.
\endgroup

\section{Limitations and Future Work}
\label{sec:limitations}

Our formulation treats humans and robots as embodiments sharing visual observations, dense actions, and spatial contact.

\subsection{Actions Outside the Field of View}

VGA covers only the observing camera's field of view.
Body motion outside this view is absent from the action representation, so the model cannot explicitly condition on these actions to predict their consequences.

\subsection{Physical Observability and Realized Motion}

Surface-normal conditions (VGA) describe the acting surface, and contact readout makes part of the predicted interaction observable.
Neither specifies mass, friction, compliance, or hidden contact forces.
The model therefore learns a distribution of visual consequences from available evidence rather than solving fully specified rigid-body dynamics.

Nominal commands can diverge from realized motion after collision or controller intervention.
Our recorded-rollout evaluation uses measured future body motion.
Forecasts conditioned on nominal commands must also account for this divergence.
Contact labels derived from distances also inherit geometry and pose error.
The predicted contact map is not a calibrated force measurement.
The VCF readout provides an auxiliary prediction, not a hard constraint enforcing physical consistency.

\end{document}